\PassOptionsToPackage{table}{xcolor}
\documentclass[10pt,twocolumn,letterpaper]{article}

\usepackage[pagenumbers]{cvpr}
\ifdefined\pdfcompresslevel
\fi

\usepackage{amsmath,amsfonts,bm}

\usepackage{url}
\usepackage{graphicx}
\usepackage{float}
\usepackage{placeins}
\usepackage{wrapfig}
\usepackage{booktabs,makecell}
\usepackage{amssymb}
\usepackage{xcolor}
\usepackage{microtype}
\definecolor{solutioncolor}{HTML}{0072B2}
\definecolor{cOneColor}{HTML}{0072B2}
\definecolor{cTwoColor}{HTML}{AD6612}
\newcommand{\cone}[1]{\textcolor{cOneColor}{\textbf{#1}}}
\newcommand{\ctwo}[1]{\textcolor{cTwoColor}{\textbf{#1}}}

\definecolor{cvprblue}{rgb}{0.21,0.49,0.74}
\usepackage[pagebackref,breaklinks,colorlinks,allcolors=cvprblue,hypertexnames=false]{hyperref}
\AtBeginDocument{%
  \crefname{figure}{Fig.}{Figs.}%
  \Crefname{figure}{Fig.}{Figs.}%
  \crefname{table}{Tab.}{Tabs.}%
  \Crefname{table}{Tab.}{Tabs.}%
  \crefname{section}{Sec.}{Secs.}%
  \Crefname{section}{Sec.}{Secs.}%
  \crefname{equation}{Eq.}{Eqs.}%
  \Crefname{equation}{Eq.}{Eqs.}%
  \crefname{appendix}{App.}{Apps.}%
  \Crefname{appendix}{App.}{Apps.}%
}

\newcommand{\methodname}{Glimmer}
\newcommand{\method}{\methodname\xspace}

\title{Bringing Imagination to Life in Generative Augmented Reality}
\definecolor{homepagepink}{HTML}{D62776}
\newcommand*{\projectpageurl}{https://glimmer-antgroup.github.io/Glimmer}
\newcommand*{\projectpagelink}{%
  Project Page:\enspace\projecturltext}
\newcommand*{\projecturltext}{%
  \href{\projectpageurl}{%
    \textcolor{homepagepink}{%
      \renewcommand*{\UrlFont}{\fontfamily{lmtt}\fontseries{b}\selectfont}%
      \expandafter\nolinkurl\expandafter{\projectpageurl}}}}

\newlength{\glimmerwordwidth}
\newcommand*{\glimmerwordmark}{%
  \settowidth{\glimmerwordwidth}{Glimmer Team}%
  \raisebox{-.031915\height}[0pt][0pt]{%
    \includegraphics[width=\glimmerwordwidth]{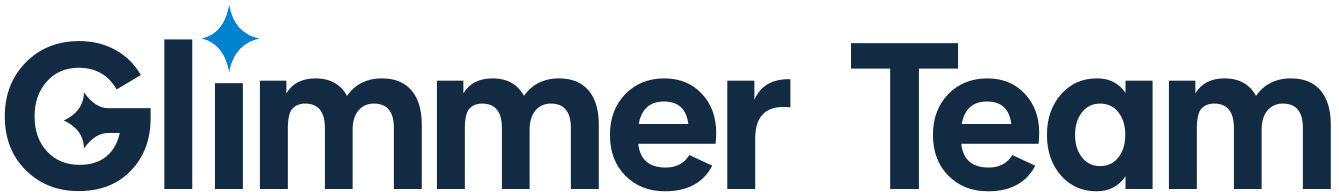}}}
\author{
Wuyang Li \quad An Cheng \quad Zhongjian Wang \quad Wenyue Li \quad Kang Zhang \\
Jingjuan Zhao \quad Jialin Yang \quad Xiaojian Zhang \quad Jinjie Gu \quad Jingting Ding \\[0.35em]
\smash[b]{\begin{tabular}[t]{@{}c@{}}
  \glimmerwordmark{}, Ant Group\\[0.1em]
  {\normalsize\projectpagelink}
\end{tabular}}%
}

\hypersetup{
  pdftitle={Bringing Imagination to Life in Generative Augmented Reality},
  pdfauthor={Wuyang Li; An Cheng; Zhongjian Wang; Wenyue Li; Kang Zhang; Jingjuan Zhao; Jialin Yang; Xiaojian Zhang; Jinjie Gu; Jingting Ding},
  pdfsubject={Glimmer: Generative Augmented Reality},
  pdfkeywords={Generative AR, Glimmer, video generation, Sync Flow, Ref Shuffle}
}
\begin{document}

\AddToShipoutPicture*{%
  \AtTextUpperLeft{\includegraphics[width=0.92in]{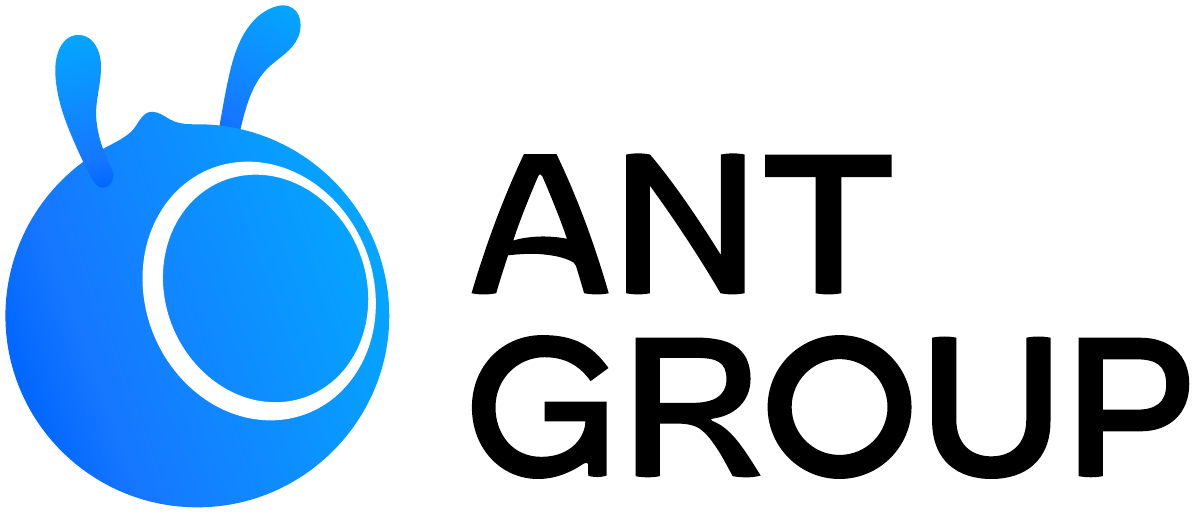}}%
}
\maketitle

\begin{abstract}
How can we bring users' imagination to life? We study generative augmented reality (GenAR), which transforms live camera streams into augmented videos through natural-language instructions. Our goal is to make imagined content look, move, and persist as a natural part of the observed world. This requires overcoming two key challenges: (1) limited long-term stability under changing viewpoints and scenes, and (2) limited dynamic realism of generated content. To tackle these issues, we present Glimmer, an end-to-end framework built around three complementary designs. First, we propose Sync Flow, a stepwise regularizer that aligns generation and extension velocity fields at matched noisy states, encouraging stable generation dynamics to carry over into video extension. Second, we propose Ref Shuffle, which spatially shuffles blocks of reference latents, encouraging the model to retain visual identity while adapting to evolving scene changes. Third, our data engine uses vision--language models (VLMs) and offline video models to synthesize aligned editing pairs with lifelike subject motion. Glimmer surpasses the best compared SOTA method by 31.15 points in blinded human evaluation (out of 100) and 1.42 points on VEFX-Reward-32B (out of 12). A live prototype demonstrates practical feasibility.
\end{abstract}

\section{Introduction}
\label{sec:introduction}

\begin{figure}[t]
\centering
\includegraphics[width=\columnwidth]{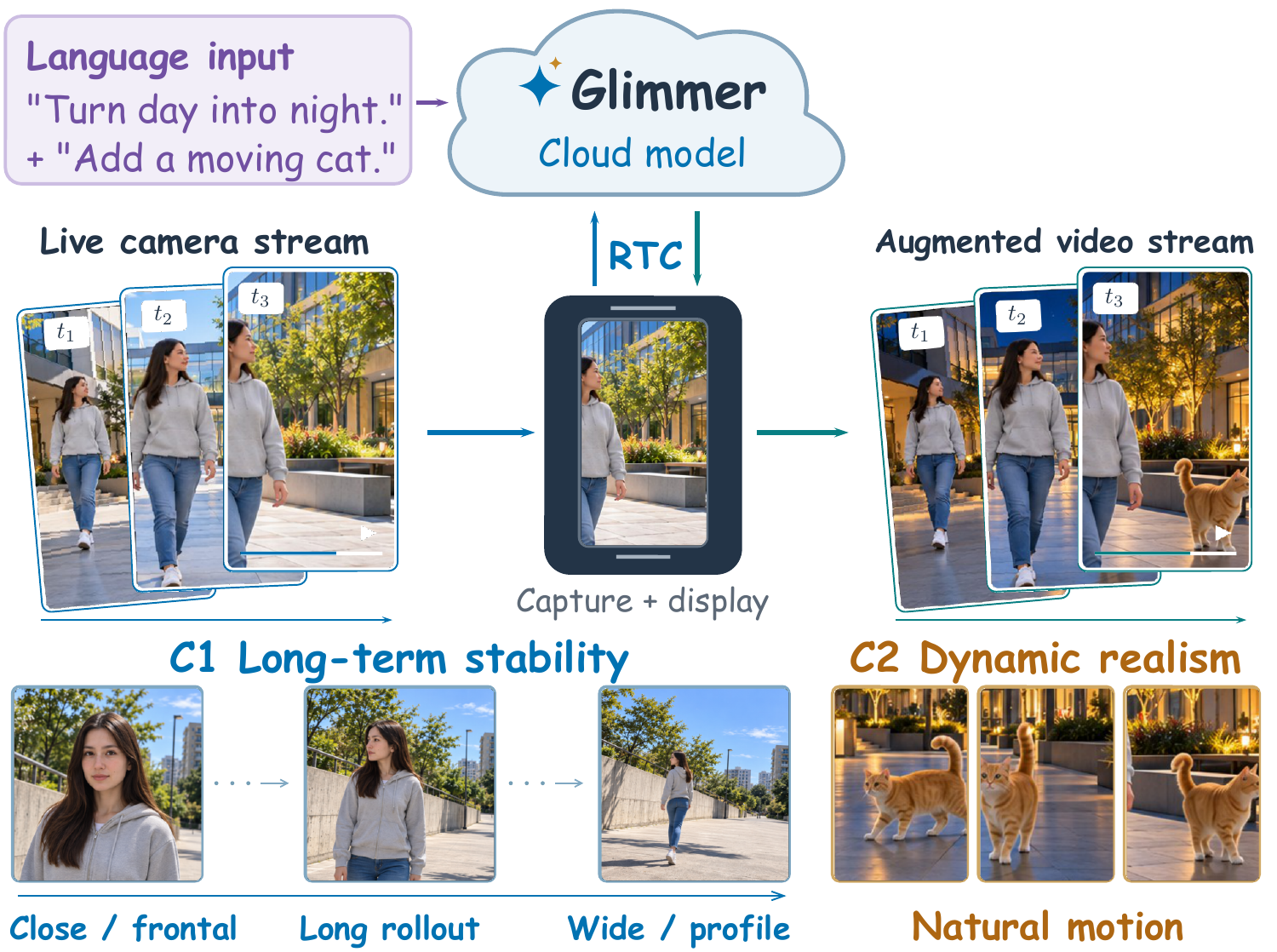}
\caption{\textbf{Generative AR.} Users can bring their imagination to life in a live smartphone camera view through natural-language instructions. GenAR faces two challenges: limited long-term stability and limited dynamic realism in practical use.}
\label{fig:genar_teaser}
\end{figure}

Augmented reality (AR) enriches the physical world with virtual content on edge devices, supporting interactive assistance and entertainment~\cite{azuma1997survey,liang2025gar}.
Conventional methods typically follow two stages: estimating camera pose and scene geometry to model the world, then placing and rendering virtual content using predefined assets.
\emph{Yet the need for custom assets and scene-specific integration makes it costly to bring users' imagination to life.}

Recent video-based world models suggest a new and promising possibility: learning implicit representations of scene structure and dynamics directly from large-scale video observations~\cite{Bar_2025_CVPR,pmlr-v235-bruce24a}.
Such representations suggest that world understanding and visual synthesis can be learned jointly.
This raises a natural question: \emph{can AR be learned end-to-end, unifying scene understanding and content augmentation within a single video generation model?}

We explore this possibility through \textbf{Generative AR (GenAR)}~\cite{liang2025gar,egoedit}, formulated as instruction-conditioned streaming video-to-video (V2V) generation. GenAR directly maps live camera observations and natural-language instructions to augmented views, reducing reliance on manually authored assets and scene-specific rendering logic.
As illustrated in \cref{fig:genar_teaser}, a cloud model edits the incoming camera stream and returns the augmented video to the edge device via real-time communication (RTC)~\cite{rfc8825}.

Recent advances in streaming and long-video generation offer two broad routes toward GenAR\footnote{Both approaches can produce video causally. Our categorization instead reflects how historical context is reused, e.g., through attention masks.}.
\emph{(1) Stateful streaming methods} reuse cached historical context across video chunks, often through causal attention and KV caching, to support efficient continuous generation~\cite{joyaiedit,sanastreaming,krearealtime,liveedit,streamdiffusionv2}.
\emph{(2) Video extension methods} denoise new chunks conditioned on preceding context, often retaining bidirectional attention within local temporal windows~\cite{streamdit,longcatavatar,helios,svi,wananimate}.

However, two challenges remain in GenAR.
\emph{\cone{(C1) Limited long-term stability under changing views.}}
Some existing methods retain initial frames as attention sinks to stabilize generation~\cite{longlive,rollingforcing}.
Yet changes in camera distance, viewpoint, and scene content during live capture can make these fixed anchors outdated and inconsistent with current observations (see \cref{fig:genar_teaser}).
\emph{\ctwo{(C2) Limited dynamic realism of generated content.}}
Commercial video models such as MiniMax H3 can produce clips longer than 10 seconds with expressive object motion~\cite{minimaxh3}, but streaming V2V models often struggle to reproduce this liveliness.
An inserted cat, for example, may exhibit only camera-induced motion without walking, turning its head, or swishing its tail, resembling an overlay without independent motion (see \cref{fig:liveness} top).

\begin{figure*}[t]
\centering
\includegraphics[width=0.98\textwidth]{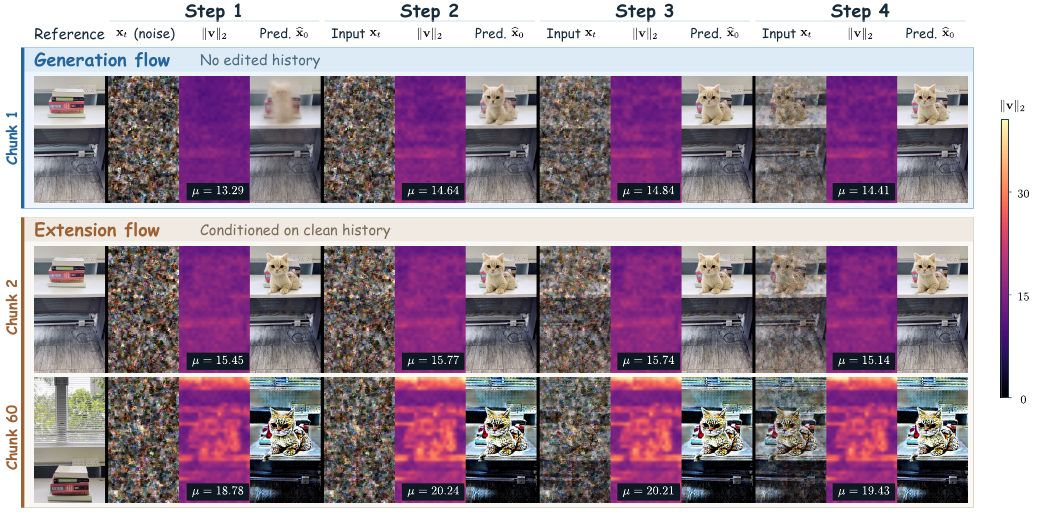}
\caption{\textbf{Generation vs. Extension Velocity Fields.} Stepwise inputs $\mathbf x_t$, velocity norms $\|\mathbf v\|_2$, and predicted clean states $\widehat{\mathbf x}_0$. The generation flow progressively forms the edited content, while the extension flow shows early context leakage in the high-noise region.}
\label{fig:intro_leakage}
\end{figure*}

We address these challenges through \textbf{two training considerations}. \emph{\cone{(1) Velocity regularization for stable video extension.}}
Prior work identifies the influence of clean context~\cite{incontextforcing,selfforcing,williams1989teacherforcing}.
Our diagnostic rollout shows earlier appearance recovery during extension (see \cref{fig:intro_leakage}), illustrating a gap between the velocity-field distributions of video generation and extension.
These observations motivate paired-history regularization of the extension velocity field, while retaining clean-history conditioning at inference.
\emph{\ctwo{(2) Synthesized training data for lifelike object motion.}}
Offline video models can supply dynamic editing targets, whereas streaming V2V requires aligned source--target supervision.
Beyond paired editing supervision~\cite{kiwiedit}, GenAR requires examples that capture the natural motion of newly introduced objects.
Translation-augmented image pairs, one part of EditStream's training mixture~\cite{editstream}, introduce displacement but do not by themselves supply articulated object motion.

We propose \textbf{\method} for GenAR.
\emph{First}, \emph{Sync Flow} regularizes clean-history video extension toward a bidirectional video generation branch at matched target states, encouraging intrinsic drift resistance through aligned denoising dynamics.
\emph{Second}, we propose \emph{Ref Shuffle} to improve appearance consistency through memory conditioning.
We construct geometrically augmented references as appearance memory and spatially shuffle them in the latent space to encourage the model to preserve subject appearance without copying reference layouts.
\emph{Third}, we construct a high-quality dataset with lifelike object motion and geometrically augmented references, jointly targeting dynamic realism and consistency (see \cref{fig:liveness} bottom). Our contributions are:

\begin{itemize}

   \item We introduce \method, an instruction-conditioned streaming GenAR framework evaluated for editing quality, temporal behavior, and inference throughput.

    \item We propose Sync Flow, a stepwise regularizer that narrows the velocity-field gap between generation and extension, improving intrinsic drift resistance in diffusion models.

    \item We introduce Ref Shuffle, which perturbs the global layout of memory while preserving local appearance, aiming to reduce dependence on reference geometry.

    \item We develop a data pipeline that provides aligned source--target clip pairs and references, targeting independent object motion and photorealistic appearance.

\end{itemize}

\section{Related Work}
\label{sec:related_work}

\noindent\textbf{From Geometric AR to Generative AR.}
Geometric AR registers virtual content to physical scenes~\cite{azuma1997survey}, supported by tracking and reconstruction systems such as PTAM, KinectFusion, and ORB-SLAM2~\cite{ptam,kinectfusion,orbslam2}.
Generative AR instead synthesizes augmented views conditioned on observations and user intent~\cite{liang2025gar}.
EgoEdit studies egocentric streaming editing with hand--object interactions~\cite{egoedit}, while SEGAR generates augmented future frames and selectively corrects them against live observations~\cite{segar}.
We formulate live augmentation as end-to-end streaming V2V conditioned on camera frames and language instructions that specify appearance changes and object actions.

\noindent\textbf{Streaming Video Generation and Editing.}
Distillation and rollout-based training enable few-step autoregressive synthesis~\cite{causvid,selfforcing,causalforcing}. StreamDiT uses a moving buffer with windowed attention~\cite{streamdit}.
Scheduling and model optimizations support interactive deployment~\cite{streamdiffusionv2,krearealtime}.
Video editing research spans streaming control~\cite{joyaiedit,sanastreaming,liveedit,editstream,editalive}, large-scale datasets~\cite{openve3m}, unified generation and editing~\cite{omnivideo2}, and regional constraints~\cite{reco}.
StreamV2V reuses historical features; Live2Diff uses unidirectional temporal attention~\cite{streamv2v,live2diff}, and StreamEdit injects source conditioning without additional training~\cite{streamedit}.
Our focus is sustained live-camera augmentation that follows changes in camera viewpoint, visible objects, and scene layout.

\noindent\textbf{Long-Video Stabilization.}
Existing work addresses long-horizon degradation in three ways~\cite{framepack,freenoise,freelong,historyguidance}.
\emph{(1) Noise manipulation.} Diffusion Forcing varies per-token noise levels, FlashI2V shifts flow-matching distributions to mitigate conditional image leakage, and In-Context Forcing uses progressively denoised contexts to balance guidance and dynamics~\cite{diffusionforcing,flashi2v,incontextforcing,hiar}.
\emph{(2) Training--inference alignment.} Self-generated or perturbed histories, corrective rollout supervision, and context-matched teachers improve robustness to test-time history~\cite{selfforcing,svi,helios,bagger,contextforcing}. These approaches reduce mismatches between training contexts and the imperfect outputs encountered during autoregressive inference.
\emph{(3) Memory anchoring.} Attention sinks, selective cache retention, spectral anchoring, and appearance-indexed memory stabilize long rollouts~\cite{longlive,rollingforcing,deepforcing,freqforcing,recapforcing,streamingt2v}. In contrast, we focus on velocity-field stability, targeting intrinsic drift resistance throughout the denoising process.

\section{Preliminaries}
\label{sec:insight}

\subsection{Problem Formulation}
\label{sec:task_definition}
Given a live video stream, GenAR aims to map source windows $\{\mathbf o^{(k)}\}$ to edited latent chunks $\{\mathbf x_0^{(k)}\}$, where $k$ indexes streaming transitions. All visual variables in the model formulation denote latent representations. The condition $\mathbf c^{(k)}$ encodes the observed source window $\mathbf o^{(k)}$, user instruction $\mathbf e$, and optional appearance reference $\mathbf r$. For $k>1$, the latest $H$ completed edited latents form the history $\mathbf h^{(k)}$, whereas the first chunk uses $\mathbf h^{(1)}=\varnothing$. The subscript $0$ denotes a clean latent without added diffusion noise.

To analyze one transition, fix $k$ and denote the current noisy target by $\mathbf x_t=\mathbf x_t^{(k)}$, with $\mathbf c=\mathbf c^{(k)}$ and $\mathbf h=\mathbf h^{(k)}$. Here $k$ indexes streaming transitions, whereas $t$ denotes the noise level along the denoising trajectory within a chunk. Following flow matching (FM)~\cite{flowmatching}, sampling follows the dynamics specified by the learned velocity field:
\begin{equation}
 \frac{\mathrm d\mathbf x_t}{\mathrm dt}
 =\mathbf v_\theta(\mathbf x_t,t;\mathbf c,\mathbf h)
 \label{eq:streaming_velocity_field}
\end{equation}
from noise ($t=1$) to the edited output ($t=0$), while holding $\mathbf c$ and $\mathbf h$ fixed. The completed chunk updates the edited history used to condition the next streaming transition.

\subsection{Conceptual Analysis: Two Flow Extremes}
\label{sec:minimal_diagnostic}
To examine a potential source of drift, we conceptually analyze a chunk-wise causal model trained with teacher forcing~\cite{williams1989teacherforcing}. With the task condition $\mathbf c$ fixed, we distinguish video generation and extension flows according to whether the completed history $\mathbf h$ is supplied:
\begin{equation}
\begin{alignedat}{2}
 \mathrm{Flow}_{\mathrm{gen}}&:\quad &
 \mathbf v_{\mathrm{gen}}&=\mathbf v_\theta(\mathbf x_t,t;\mathbf c,\varnothing),\\
 \mathrm{Flow}_{\mathrm{ext}}&:\quad &
 \mathbf v_{\mathrm{ext}}&=\mathbf v_\theta(\mathbf x_t,t;\mathbf c,\mathbf h).
\end{alignedat}
\label{eq:chunk_prediction_regimes}
\end{equation}
Here $\varnothing$ removes only edited history. We then analyze how the two velocity fields affect the generated outputs.

\noindent{\textbf{(1) Generation Flow: Velocity Stability, Temporal Discontinuity.}}
$\mathrm{Flow}_{\mathrm{gen}}$ generates each chunk from the task conditions alone, using FM for first-chunk generation~\cite{flowmatching}. Generating each chunk without edited history removes the direct feedback path through previously generated outputs. However, it does not enforce temporal continuity across chunk boundaries.
More detailed conditions, such as explicit text descriptions, may alleviate these discontinuities but do not explicitly enforce continuity across chunk boundaries.

\noindent{\textbf{(2) Extension Flow: Temporal Continuity, Velocity Instability.}}
$\mathrm{Flow}_{\mathrm{ext}}$ additionally conditions on the edited history $\mathbf h$ at every denoising step, coupling adjacent chunks for temporal continuity. However, temporal continuity does not ensure velocity stability: the velocity field is sensitive to history variations and is not explicitly constrained by the stable generation field. This sensitivity can destabilize denoising dynamics and cause appearance drift~\cite{helios,svi,selfforcing}.

\par\smallskip
\begingroup
\setlength{\fboxsep}{5pt}
\setlength{\fboxrule}{0.4pt}
\noindent\fcolorbox{solutioncolor!55!black}{solutioncolor!4}{%
\parbox{\dimexpr\linewidth-2\fboxsep-2\fboxrule\relax}{%
\textbf{Design Principle.} Retain clean history for continuity while regularizing its influence on target denoising through a paired generation reference.}}
\par\endgroup\vspace{2pt}

\subsection{Empirical Diagnosis: A Velocity-Field Gap}
\label{sec:empirical_diagnostic}
\Cref{fig:intro_leakage} compares generation (Chunk $1$) and extension (Chunk $k>1$) during an autoregressive rollout of a simple teacher-forcing model with 4-step distillation. At each denoising step, it shows the input state $\mathbf x_t$, velocity-norm map $\|\mathbf v\|_2$, and predicted clean state \mbox{$\widehat{\mathbf x}_0=\mathbf x_t-t\mathbf v$}. These visualizations show velocity magnitudes and the resulting clean predictions, enabling qualitative comparison of the two flows.

\noindent{\textbf{(1) Generation Flow: Progressive Content Formation.}}
Without edited history, the initial clean prediction is blurred and structurally ambiguous at high noise levels. The cat's structure becomes progressively clearer over subsequent denoising steps, suggesting that the generation flow gradually forms appearance along the denoising trajectory.

\noindent{\textbf{(2) Extension Flow: Early Appearance Formation and Velocity Amplification.}}
With clean history, the predicted clean state already resolves the cat's structure at the first denoising step, although $\mathbf{x}_t$ remains dominated by noise. Later steps largely preserve this structure while amplifying texture and contrast. In this example, the first-step mean velocity norm rises from $13.29$ in the initial chunk to $18.78$ in the last, showing increased magnitude alongside degradation.

\noindent\textbf{Remark.} These observations suggest that clean history can provide an appearance shortcut, shifting denoising from progressive content formation to repeated detail refinement\footnote{Recent work~\cite{incontextforcing} addresses similar leakage through history-noise scheduling. Diffusion Forcing~\cite{diffusionforcing} also uses noisy history to stabilize rollouts. Such inference partially masks historical cues and can compromise temporal consistency, complicate KV caching, and increase latency~\cite{selfforcing}.}. We therefore propose Sync Flow, which regularizes extension velocities toward those of a bidirectional generation branch at matched noisy states. This regularization aims to mitigate context leakage and appearance drift while preserving clean-history guidance for temporal continuity.

\FloatBarrier

\vspace{-4pt}
\section{\methodname}
\label{sec:method}

\begin{figure}[t]
\vspace{-2pt}
\centering
\includegraphics[width=\columnwidth]{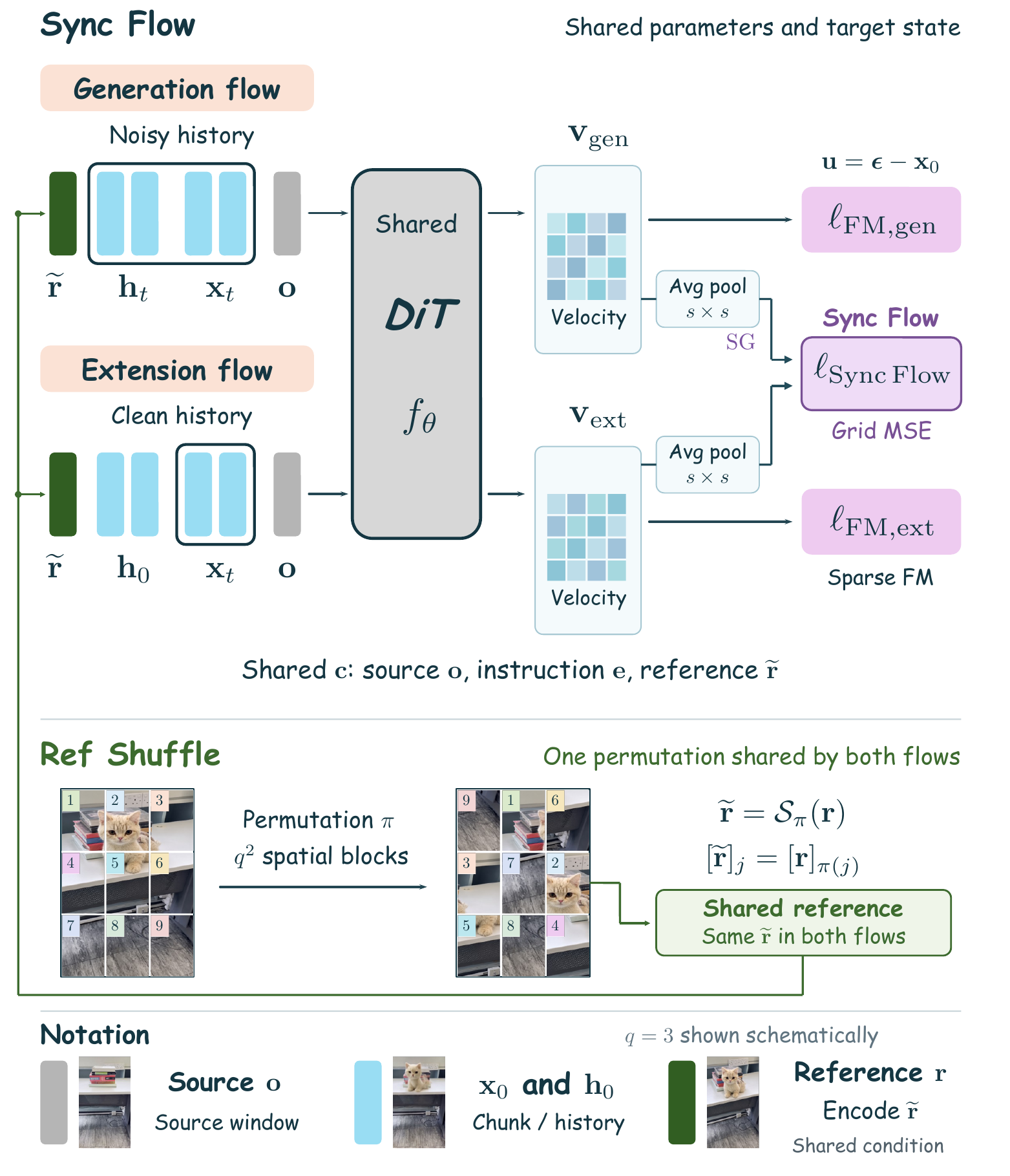}
\caption{\textbf{\methodname.} Sync Flow uses the generation velocity $\mathbf v_{\mathrm{gen}}$ to regularize the extension velocity $\mathbf v_{\mathrm{ext}}$ within a shared DiT. Ref Shuffle uses augmented references to improve consistency.}
\label{fig:overall}
\vspace{-4pt}
\end{figure}

\method is trained on aligned source--target clip pairs with editing instructions $\mathbf e$ (\cref{fig:overall}), optionally using an additional reference image supplied by the user or obtained from the video stream. \emph{(1) Sync Flow} couples both flows through a shared diffusion transformer (DiT) $f_\theta$. At noise level $t$, the generation flow performs bidirectional denoising with noisy history $\mathbf h_t$ to predict $\mathbf v_{\mathrm{gen}}$, while the extension flow uses clean history $\mathbf h_0$ to predict $\mathbf v_{\mathrm{ext}}$. The flow alignment loss $\ell_{\mathrm{Sync\,Flow}}$ regularizes $\mathbf v_{\mathrm{ext}}$ toward $\mathbf v_{\mathrm{gen}}$ to promote velocity-field stability. \emph{(2) Ref Shuffle} spatially shuffles blocks of the reference $\mathbf r$ during training and inference, preserving local appearance cues within each block while reducing reliance on the reference's original spatial arrangement.

\subsection{Sync Flow}
\label{sec:sync_flow}

Given a source--target video clip pair, we sample a local window from the target clip's latent sequence and partition it into $H$ history latents $\mathbf h_0$ and a target chunk $\mathbf x_0$ comprising the next $F$ latents. Optionally, we sample an appearance reference $\mathbf r$ from candidates associated with the same clip pair (\cref{sec:data_pipeline}) and process it into $\widetilde{\mathbf r}$ as described in \cref{sec:ref_shuffle}. We concatenate the aligned source window $\mathbf o$ with $\widetilde{\mathbf r}$ and combine this visual input with the text instruction $\mathbf e$ to form the shared task conditions $\mathbf c$ for generating $\mathbf x_0$ from $\mathbf h_0$.

\noindent\textbf{Paired Velocity Predictions.}
Sync Flow aims to stabilize video extension with a drift-resistant generation flow. To this end, we construct two flows with different history conditions. Specifically, for each local window $(\mathbf h_0,\mathbf x_0)$, we sample a noise level $t\sim p(t)$ and independent standard Gaussian noise samples $\boldsymbol\epsilon$ and $\boldsymbol\xi$ for the target and history. Both flows use the same noisy target and flow-matching target velocity:
\begin{equation}
 \mathbf x_t=(1-t)\mathbf x_0+t\boldsymbol\epsilon,
 \qquad \mathbf u=\boldsymbol\epsilon-\mathbf x_0.
 \label{eq:paired_target_path}
\end{equation}
The shared model $f_\theta$ parameterizes the velocity predictor $\mathbf v_\theta$ in \cref{sec:insight}. Its final argument below specifies the history noise level. Predictions and losses are evaluated only at the $F$ target positions when the history is clean.

\begin{figure*}[t]
\centering
\includegraphics[width=\textwidth]{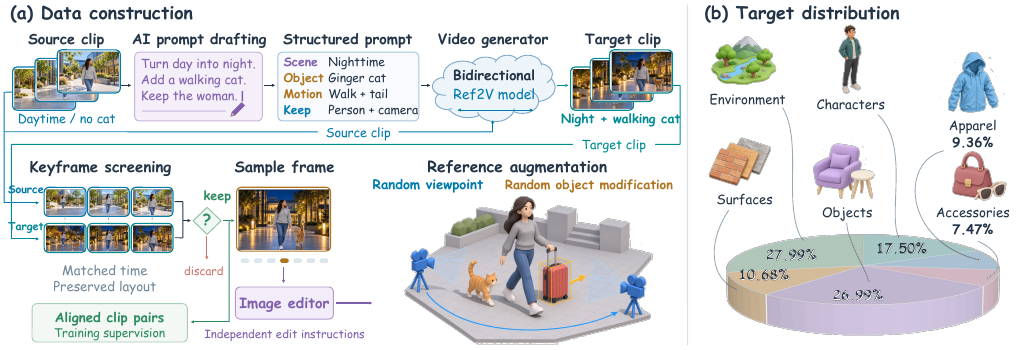}
\caption{\textbf{Data Construction and Target Distribution.} (a) We use an AI-assisted offline pipeline to synthesize long video clips with lifelike motion and construct geometrically augmented references. (b) Distribution of editing targets across categories reflecting real user scenarios.}
\label{fig:data_pipeline}
\vspace{-4pt}
\end{figure*}

To establish the \emph{generation flow}, we first corrupt $\mathbf h_0$ to the same noise level as $\mathbf x_t$ and jointly denoise the history and target. The target-chunk velocity is
\begin{equation}
\begin{aligned}
 \mathbf h_t&=(1-t)\mathbf h_0+t\boldsymbol\xi,\\
 \mathbf v_{\mathrm{gen}}&=\mathbf v_\theta(\mathbf x_t,t;\mathbf c,\mathbf h_t,t).
\end{aligned}
\label{eq:forward_one}
\end{equation}
History and target form a joint bidirectional denoising window. This relaxes the strictly history-free flow in \cref{eq:chunk_prediction_regimes} by retaining history at the same noise level.

To establish the \emph{extension flow}, we keep $\mathbf h_0$ noise-free and predict the velocity at the same target state:
\begin{equation}
 \mathbf v_{\mathrm{ext}}=\mathbf v_\theta(\mathbf x_t,t;\mathbf c,\mathbf h_0,0).
 \label{eq:extension_flow}
\end{equation}
The two flows share model parameters, $\mathbf x_t$, $t$, and $\mathbf c$; only the history state and its noise level differ. During training, $\mathbf h_0$ comes from the target clip. At inference, this branch instead receives previously generated history.

\noindent\textbf{Velocity Regularization.}
\label{sec:x0_consistency}
In FM, the model predicts velocities rather than the clean target $\mathbf x_0$ directly. One-step integration gives a clean-state estimate $\widehat{\mathbf x}_{0,b}=\mathbf x_t-t\mathbf v_b$, where $b\in\{\mathrm{gen},\mathrm{ext}\}$. At the shared noisy target state $\mathbf x_t$ and noise level $t$, the mean squared error (MSE) between the two clean-state estimates satisfies the following identity:
\begin{equation}
 \operatorname{MSE}\!\left(\widehat{\mathbf x}_{0,\mathrm{ext}},
 \operatorname{SG}\!(\widehat{\mathbf x}_{0,\mathrm{gen}})\right)
 \!=\!t^2\operatorname{MSE}\!\left(\mathbf v_{\mathrm{ext}},
 \operatorname{SG}\!(\mathbf v_{\mathrm{gen}})\right).
\label{eq:clean_readouts}
\end{equation}
Here $\operatorname{SG}$ denotes stop-gradient, and MSE averages over tensor elements. However, we empirically find that pointwise velocity alignment may compete with the FM objective, as the combined loss favors a weighted average of the ground-truth velocity and the generation velocity. \emph{To mitigate this tension, we relax pointwise alignment to matching the means of local velocity distributions.} This constrains their first-order statistics while allowing within-region variations to differ. Specifically, $\mathcal P_s$ averages each non-overlapping $s\times s$ spatial block in the latent space, aligning the pooled extension velocity with the corresponding generation velocity:
\begin{equation}
 \ell_{\mathrm{Sync\,Flow}}=
\!t^2 \operatorname{MSE}\!\left(
 \mathcal P_s(\mathbf v_{\mathrm{ext}}),
 \operatorname{SG}\!\left[\mathcal P_s(\mathbf v_{\mathrm{gen}})\right]
 \right).
 \label{eq:x0_consistency}
\end{equation}
We apply SG to make the alignment directional. This encourages the extension to inherit the generation flow's denoising behavior without transferring context leakage to the generation flow, as justified in \cref{tab:sync_flow_ablation}.
\begin{table*}[t]
\centering\footnotesize
\caption{\textbf{Blinded Human Evaluation.}
Scores range from 0 to 100; higher is better.
IF: instruction following; RQ: rendering quality; EP: edited-subject preservation; EE: unedited-region preservation; PL: plausibility; AES: aesthetics; TS: temporal stability; SF: state following.
Parenthesized superscripts indicate ranks, with ties sharing a rank; bold marks the best score in each column.}
\label{tab:main_results}
\setlength{\tabcolsep}{1.6pt}
\renewcommand{\arraystretch}{1.03}
\resizebox{0.95\textwidth}{!}{%
\begin{tabular}{@{}l|c|ccccccc|ccc@{}}
\hline
Method & Overall $\uparrow$ & \multicolumn{7}{c|}{Static criteria $\uparrow$} & \multicolumn{3}{c}{Dynamic criteria $\uparrow$}\\
\cline{3-12}
 & & Total & IF & RQ & EP & EE & PL & AES & Total & TS & SF\\
\hline
Krea Realtime 14B~\cite{krearealtime} & 13.36\textsuperscript{(4)} & 32.7\textsuperscript{(5)} & 18.1\textsuperscript{(3)} & 30.1\textsuperscript{(3)} & 36.1\textsuperscript{(5)} & 42.2\textsuperscript{(5)} & 8.4\textsuperscript{(6)} & 44.6\textsuperscript{(5)} & 11.3\textsuperscript{(5)} & 10.8\textsuperscript{(5)} & 12.0\textsuperscript{(5)}\\
StreamDiffusionV2~\cite{streamdiffusionv2} & 12.67\textsuperscript{(5)} & 25.6\textsuperscript{(6)} & 18.1\textsuperscript{(3)} & 7.2\textsuperscript{(6)} & 32.5\textsuperscript{(6)} & 42.2\textsuperscript{(5)} & 12.0\textsuperscript{(5)} & 33.7\textsuperscript{(6)} & 7.7\textsuperscript{(6)} & 9.6\textsuperscript{(6)} & 4.8\textsuperscript{(6)}\\
StreamEdit~\cite{streamedit} & 14.75\textsuperscript{(3)} & 59.8\textsuperscript{(3)} & 13.3\textsuperscript{(5)} & 38.6\textsuperscript{(2)} & 62.7\textsuperscript{(4)} & 74.7\textsuperscript{(4)} & 44.6\textsuperscript{(3)} & 79.5\textsuperscript{(2)} & 58.3\textsuperscript{(3)} & 43.4\textsuperscript{(3)} & 80.7\textsuperscript{(3)}\\
SANA-Streaming~\cite{sanastreaming} & 8.18\textsuperscript{(6)} & 55.7\textsuperscript{(4)} & 10.8\textsuperscript{(6)} & 16.9\textsuperscript{(5)} & 72.3\textsuperscript{(3)} & 80.7\textsuperscript{(3)} & \textbf{56.6}\textsuperscript{(1)} & 53.0\textsuperscript{(4)} & 58.6\textsuperscript{(2)} & 47.0\textsuperscript{(2)} & 75.9\textsuperscript{(4)}\\
JoyAI-Video-Edit~\cite{joyaiedit} & 27.45\textsuperscript{(2)} & 62.3\textsuperscript{(2)} & 28.9\textsuperscript{(2)} & 27.7\textsuperscript{(4)} & 74.7\textsuperscript{(2)} & 88.0\textsuperscript{(2)} & 42.2\textsuperscript{(4)} & 79.5\textsuperscript{(2)} & 51.1\textsuperscript{(4)} & 28.9\textsuperscript{(4)} & 84.3\textsuperscript{(2)}\\
\hline
\methodname{} (Ours) & \textbf{58.60}\textsuperscript{(1)} & \textbf{80.0}\textsuperscript{(1)} & \textbf{75.9}\textsuperscript{(1)} & \textbf{83.1}\textsuperscript{(1)} & \textbf{80.7}\textsuperscript{(1)} & \textbf{91.6}\textsuperscript{(1)} & 51.8\textsuperscript{(2)} & \textbf{89.2}\textsuperscript{(1)} & \textbf{67.7}\textsuperscript{(1)} & \textbf{54.2}\textsuperscript{(1)} & \textbf{88.0}\textsuperscript{(1)}\\
\hline
\end{tabular}}
\end{table*}

\begin{table}[t]
\centering\small
\caption{\textbf{Efficiency.} Performance at 720p across sampling steps.}
\begin{tabular*}{\columnwidth}{@{\extracolsep{\fill}}crrrrr@{}}
\toprule
Steps & \multicolumn{2}{c}{JoyAI-Video-Edit}
      & \multicolumn{2}{c}{\method (Ours)} & Speedup\\
\cmidrule(lr){2-3}\cmidrule(lr){4-5}
 & Time (s) $\downarrow$ & FPS $\uparrow$
 & Time (s) $\downarrow$ & FPS $\uparrow$ & (FPS)\\
\midrule
1 & 17.31 & 28.14 & \textbf{7.15}  & \textbf{61.18} & $2.17\times$\\
2 & 17.59 & 27.96 & \textbf{10.22} & \textbf{42.63} & $1.52\times$\\
4 & 22.73 & 21.04 & \textbf{16.69} & \textbf{26.03} & $1.24\times$\\
\bottomrule
\end{tabular*}
\label{tab:efficiency}
\end{table}

\subsection{Ref Shuffle}
\label{sec:ref_shuffle}
GenAR requires identity consistency under rapid camera and subject motion. Sync Flow reduces visual drift but lacks explicit identity memory. Reference conditioning provides identity cues but may impose spatial bias~\cite{li2026everanimate} or suppress motion~\cite{yang2025infinitetalkaudiodrivenvideogeneration,longcatavatar}. Ref Shuffle mitigates these effects at both the data and method levels, preserving identity without fixing pose or location. \Cref{fig:liveness} illustrates the cat's consistent appearance after leaving and re-entering the camera view.

\noindent\textbf{Reference Simulation and Sampling.}
In GenAR, a reference provides useful appearance cues even when its viewpoint and composition differ from the current observation.
Accordingly, \emph{from the data perspective}, we simulate such mismatches by applying viewpoint and content edits to construct reference candidates (\cref{sec:data_pipeline}), while keeping the supervised window $(\mathbf h_0,\mathbf x_0)$ unchanged.
Sampling from these candidates encourages the model to extract reusable appearance cues without requiring close geometric or content alignment between the reference and the current observation.

\noindent\textbf{Spatial Shuffle.}
We further reduce layout dependence by shuffling reference blocks \emph{from the method perspective}. Our key insight is that local appearance patterns can convey identity even when their global spatial arrangement is no longer relevant to the current scene.
This is analogous to twisting a \emph{Rubik's cube: the arrangement changes, but the contents of each piece are retained.}
Specifically, we partition the spatial grid of $\mathbf r$ into $q\times q$ equal blocks, with an integer $q\geq1$, and sample a permutation $\pi$ of their row-major indices:
\begin{equation}
 [\widetilde{\mathbf r}]_j=[\mathcal S_\pi(\mathbf r)]_j=[\mathbf r]_{\pi(j)},
 \qquad j=1,\ldots,q^2.
 \label{eq:ref_shuffle}
\end{equation}
All channels of each block move together, preserving latent values and within-block structure while perturbing the global arrangement.
By making block locations unreliable as spatial cues, shuffling encourages the model to use the reference for appearance conditioning while allowing the current observation to guide scene layout.

\noindent\textbf{Remark.}
Unlike first-frame attention sinks~\cite{longlive}, whose fixed anchors can become inconsistent under camera motion, Ref Shuffle provides optional identity cues. Training with geometrically augmented references (\cref{sec:data_pipeline}) encourages appearance consistency. Sync Flow promotes stable generation and provides the dominant performance gain (\cref{tab:components}).

\subsection{Training and Inference}
\label{sec:training_inference}
\label{sec:efficient_rolling}
\label{sec:streaming_components}

\noindent\textbf{Bidirectional I2I and V2V Pretraining.}
To address limited V2V editing data, we pretrain a bidirectional model $f_{\theta_{\mathrm{pre}}}$ on large-scale image-to-image (I2I) data, then adapt it using aligned source--target clips. During V2V training, we vary temporal bucket lengths to prepare the generation flow for adaptation to streaming video inputs.

\noindent\textbf{Streaming Adaptation.}
Starting from $f_{\theta_{\mathrm{pre}}}$, we train a streaming LoRA~\cite{lora} with \emph{Sync Flow} and \emph{Ref Shuffle}. Both flows share the adapted parameters $\theta_{\mathrm{str}}=\theta_{\mathrm{pre}}+\Delta\theta_{\mathrm{str}}$ and the same reference augmentation. The training objective is
\begin{equation}
 \mathcal L=\ell_{\mathrm{FM,init}}
 +\ell_{\mathrm{FM},\mathrm{gen}}
 +\lambda_1\ell_{\mathrm{FM},\mathrm{ext}}
 +\lambda_2\ell_{\mathrm{Sync\,Flow}}.
\label{eq:expected_objective}
\end{equation}
Here, $\ell_{\mathrm{FM,init}}$ supervises first-chunk generation without edited history. For $b\in\{\mathrm{gen},\mathrm{ext}\}$, $\ell_{\mathrm{FM},b}$ supervises pointwise velocities, with $\mathbf u$ defined in \cref{eq:paired_target_path}. The generation and extension FM objectives use noisy and clean history, respectively. Sync Flow (\cref{eq:x0_consistency}) regularizes extension velocities. The nonnegative weights $\lambda_1$ and $\lambda_2$ balance extension FM and velocity alignment. A separate LoRA, with weight update $\Delta\theta_{\mathrm{DMD}}$, is trained on the same pretrained backbone using DMD2~\cite{dmd2} to enable few-step sampling.

\begin{figure}[t]
\edef\durationpreviousfigure{\number\value{figure}}
\addtocounter{figure}{1}
\centering
\includegraphics[width=\columnwidth]{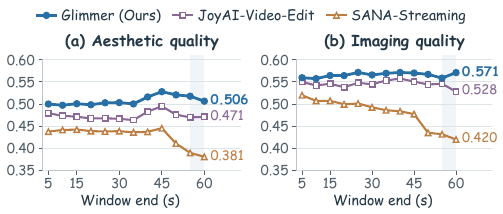}
\captionof{figure}{\textbf{Visual Quality over Time.} Glimmer maintains stable visual quality as video duration increases.}
\label{fig:quality_duration}
\vspace{-5pt}
\setcounter{figure}{\durationpreviousfigure}
\end{figure}

\noindent\textbf{Inference and Deployment.}
After the first chunk, the extension flow denoises $F$ new latents conditioned on the latest $H$ generated latents, $\mathbf c$, and the source video $\mathbf o$. The reference latent $\mathbf r$ is encoded from a user-provided image or defaults to the first generated target latent. Ref Shuffle spatially permutes its blocks to produce $\widetilde{\mathbf r}$. The new latents are decoded causally into frames. For deployment, we implement an RTC-based prototype and stream decoded frames back for playback. The current setup achieves a capture-to-display latency below $1\,\mathrm{s}$, supporting the practical feasibility of GenAR. Details are provided in the supplement.

\begin{table*}[!t]
\vspace{-2pt}
\centering
\begin{minipage}[t]{0.46\textwidth}
\vspace{0pt}
\centering\small
\captionsetup{skip=6pt}
\caption{\textbf{VEFX-Reward-32B.} Overall: 3--12; criteria: 1--4. IF: instruction following; RQ: rendering quality; EE: edit exclusivity.}
\label{tab:vefx_results}
\begin{minipage}[t][105pt][t]{\linewidth}
\vspace{0pt}
\setlength{\tabcolsep}{2pt}
\renewcommand{\arraystretch}{1.2496}
\resizebox{\linewidth}{!}{%
\begin{tabular}{@{}l|c|ccc@{}}
\hline
Method & Overall & IF & RQ & EE\\
\hline
Krea Realtime 14B~\cite{krearealtime} & 5.608\textsuperscript{(4)} & 1.742\textsuperscript{(3)} & 2.426\textsuperscript{(4)} & 1.439\textsuperscript{(5)}\\
StreamDiffusionV2~\cite{streamdiffusionv2} & 5.318\textsuperscript{(5)} & 1.729\textsuperscript{(4)} & 2.259\textsuperscript{(5)} & 1.330\textsuperscript{(6)}\\
StreamEdit~\cite{streamedit} & 6.415\textsuperscript{(3)} & 1.603\textsuperscript{(5)} & 2.567\textsuperscript{(3)} & 2.245\textsuperscript{(3)}\\
SANA-Streaming~\cite{sanastreaming} & 5.236\textsuperscript{(6)} & 1.310\textsuperscript{(6)} & 1.860\textsuperscript{(6)} & 2.066\textsuperscript{(4)}\\
JoyAI-Video-Edit~\cite{joyaiedit} & 7.661\textsuperscript{(2)} & 2.133\textsuperscript{(2)} & 2.863\textsuperscript{(2)} & 2.664\textsuperscript{(2)}\\
\hline
\methodname{} (Ours) & \textbf{9.080}\textsuperscript{(1)} & \textbf{3.032}\textsuperscript{(1)} & \textbf{3.294}\textsuperscript{(1)} & \textbf{2.754}\textsuperscript{(1)}\\
\hline
\end{tabular}}
\end{minipage}
\end{minipage}\hfill
\begin{minipage}[t]{0.485\textwidth}
\vspace{0pt}
\centering\small
\captionsetup{skip=6pt}
\caption{\textbf{VBench-Long (60\,s T2V).} Superscripts show ranks with ties; bold marks the best score per column.}
\label{tab:t2v_results}
\begin{minipage}[t][105pt][t]{\linewidth}
\vspace{0pt}
\setlength{\tabcolsep}{3pt}
\renewcommand{\arraystretch}{1.05}
\resizebox{\linewidth}{!}{%
\begin{tabular}{@{}l|cccc@{}}
\hline
Method & \makecell{Subject\\consist. $\uparrow$} & \makecell{Background\\consist. $\uparrow$} & \makecell{Motion\\smooth. $\uparrow$} & \makecell{Imaging\\quality $\uparrow$}\\
\hline
Teacher Forcing~\cite{williams1989teacherforcing} & 0.9663\textsuperscript{(6)} & 0.9631\textsuperscript{(5)} & 0.9907\textsuperscript{(2)} & 0.6532\textsuperscript{(5)}\\
Self Forcing~\cite{selfforcing} & 0.9792\textsuperscript{(3)} & 0.9631\textsuperscript{(5)} & 0.9897\textsuperscript{(3)} & 0.6688\textsuperscript{(3)}\\
Causal Forcing~\cite{causalforcing} & 0.9610\textsuperscript{(7)} & 0.9577\textsuperscript{(7)} & 0.9747\textsuperscript{(7)} & 0.6458\textsuperscript{(6)}\\
Helios~\cite{helios} & 0.9695\textsuperscript{(5)} & 0.9654\textsuperscript{(3)} & 0.9854\textsuperscript{(6)} & 0.5727\textsuperscript{(7)}\\
HiAR~\cite{hiar} & 0.9817\textsuperscript{(2)} & 0.9640\textsuperscript{(4)} & 0.9889\textsuperscript{(4)} & 0.7194\textsuperscript{(2)}\\
LongLive-2.0~\cite{longlive2} & 0.9789\textsuperscript{(4)} & 0.9683\textsuperscript{(2)} & 0.9881\textsuperscript{(5)} & 0.6685\textsuperscript{(4)}\\
\hline
\textbf{\methodname{}} & \textbf{0.9857}\textsuperscript{(1)}& \textbf{0.9761}\textsuperscript{(1)}& \textbf{0.9923}\textsuperscript{(1)}& \textbf{0.7355}\textsuperscript{(1)}\\
\hline
\end{tabular}}
\end{minipage}
\end{minipage}
\par\vspace{5pt}
\centering
\begin{minipage}[t]{0.33\textwidth}
\vspace{0pt}
\centering\footnotesize
\caption{\textbf{Component Ablations.}}
\label{tab:components}
\setlength{\tabcolsep}{2pt}
\renewcommand{\arraystretch}{1.05}
\begin{tabular}{@{}cccccc@{}}
\toprule
Sync & Ref & Total & IF & RQ & EE\\
Flow & Shuffle & (3--12) & (1--4) & (1--4) & (1--4)\\
\midrule
-- & -- & 4.805 & 1.494 & 1.842 & 1.470\\
$\checkmark$ & -- & 8.136 & \textbf{1.974} & 3.336 & 2.826\\
-- & $\checkmark$ & 5.995 & 1.533 & 2.424 & 2.039\\
\rowcolor{gray!12}
$\checkmark$ & $\checkmark$ & \textbf{8.256} & 1.931 & \textbf{3.367} & \textbf{2.958}\\
\bottomrule
\end{tabular}
\end{minipage}\hfill
\begin{minipage}[t]{0.325\textwidth}
\vspace{0pt}
\centering\footnotesize
\caption{\textbf{Sync Flow Ablations.}}
\label{tab:sync_flow_ablation}
\setlength{\tabcolsep}{2pt}
\renewcommand{\arraystretch}{1.05}
\edef\ablationrowpad{\the\dimexpr\baselineskip/3\relax}
\begin{tabular}{@{}lcccc@{}}
\toprule
Variant & Total & IF & RQ & EE\\
 & (3--12) & (1--4) & (1--4) & (1--4)\\
\midrule
\rowcolor{gray!12}
Full & \textbf{8.256} & \textbf{1.931} & \textbf{3.367} & \textbf{2.958}\\[\ablationrowpad]
w/o stop-grad & 7.999 & 1.910 & 3.270 & 2.819\\[\ablationrowpad]
w/o loss & 5.489 & 1.809 & 2.029 & 1.651\\[\ablationrowpad]
\bottomrule
\end{tabular}
\end{minipage}\hfill
\begin{minipage}[t]{0.325\textwidth}
\vspace{0pt}
\centering\footnotesize
\caption{\textbf{Ref Shuffle Ablations.} }
\label{tab:ref_shuffle_ablation}
\setlength{\tabcolsep}{2pt}
\renewcommand{\arraystretch}{1.05}
\begin{tabular}{@{}lccccc@{}}
\toprule
Source & Grid & Total & IF & RQ & EE\\
 & & (3--12) & (1--4) & (1--4) & (1--4)\\
\midrule
Self & Off & 7.932 & 1.999 & 3.225 & 2.708\\
Self & $4\times4$ & 8.116 & \textbf{2.018} & 3.357 & 2.741\\
Self & $8\times8$ & 7.946 & 1.956 & 3.278 & 2.712\\
\rowcolor{gray!12}
Aug. (Full) & $8\times8$ & \textbf{8.256} & 1.931 & \textbf{3.367} & \textbf{2.958}\\
\bottomrule
\end{tabular}
\end{minipage}
\end{table*}

\section{Data Construction Pipeline}
\label{sec:data_pipeline}

Paired V2V editing data remain scarce and provide limited supervision for lifelike subject motion independent of camera motion (\cref{fig:liveness}). In GenAR, generated content should remain realistic under rapid camera motion and scene changes. To address this gap, we construct a dataset using an offline video model~\cite{minimaxh3}, along with reference simulations for changes in viewpoint and visible scene content (\cref{fig:data_pipeline}).

\noindent\textbf{Source--Target Pair Construction.}
We collect videos from diverse environments and use vision--language models (VLMs) to draft structured prompts specifying edited entities and subject actions. Explicit action descriptions encourage edited subjects to exhibit realistic motion. Editing targets cover diverse real AR scenarios; see \cref{fig:data_pipeline}(b). We use an offline video model~\cite{minimaxh3} to synthesize long target clips, then extract source--target keyframes for human review, retaining pairs with valid correspondence and correctly applied edits.

\noindent\textbf{Geometric Reference Simulation.}
In live GenAR, camera motion changes perspective, scale, and layout, while objects entering or leaving view change visible content. To simulate these reference--observation mismatches, we randomly sample frames from each accepted target video and independently create viewpoint edits that preserve scene content and object edits that add or remove selected objects. These variants provide reference candidates for Ref Shuffle training (\cref{sec:ref_shuffle}). Training encourages reuse of reference appearance rather than spatial layout.

\section{Experiments}
\label{sec:experiments}
\textbf{Dataset.} Our training dataset contains $60K$ video clip pairs. The main GenAR comparison pairs instructions with 83 long videos from edge devices (e.g., smartphones) and the Internet, covering diverse real use cases. Clips last 25--75 seconds and feature stationary or moving cameras. Evaluation uses VEFX-Reward~\cite{vefxbench} and blinded human assessment, covering static editing quality and dynamic behavior.

\noindent\textbf{Implementation.} Glimmer is built on LTX-2.5~\cite{ltx25} and trained on an H200 compute cluster. We generate $F=2$ latent frames conditioned on $H=2$ history latents. In \cref{eq:expected_objective}, $\lambda_1=0.5$ and $\lambda_2=1.0$. The spatial block size is $2\times2$ in \cref{eq:x0_consistency}. See the supplement for more details.

\subsection{Comparison with State-of-the-Art Methods}
\noindent\textbf{Human Assessment.}
In \Cref{tab:main_results}, \method scores 58.60, exceeding JoyAI-Video-Edit's 27.45 by 31.15 points, and leads on seven of eight criteria. Temporal stability reaches 54.2 versus the best SOTA score of 47.0; state following reaches 88.0 versus 84.3. SANA-Streaming retains higher plausibility. \Cref{fig:liveness} illustrates the motion quality.

\noindent\textbf{Efficiency.}
We evaluate \method and JoyAI-Video-Edit~\cite{joyaiedit} at 720p on 4 H200 GPUs. We report processing time and separately measured steady-state FPS. In \cref{tab:efficiency}, \method reaches 61.18 FPS with one denoising step, yielding a $2.17\times$ throughput gain over JoyAI-Video-Edit~\cite{joyaiedit}. The gains remain $1.52\times$ and $1.24\times$ at 2 and 4 steps, respectively.

\noindent\textbf{Editing-Specific Automatic Scores.}
On the main benchmark (\Cref{tab:vefx_results}), \method scores 9.080/12 versus 7.661 for JoyAI-Video-Edit, the best compared SOTA method, a gain of 1.419 points. \method also leads in IF (3.032), RQ (3.294), and EE (2.754), verifying the effectiveness.

\noindent\textbf{Long-Term Stability.} \Cref{fig:quality_duration} compares VBench aesthetic and imaging quality~\cite{vbench} over time. \method stays above SANA-Streaming~\cite{sanastreaming} and JoyAI-Video-Edit~\cite{joyaiedit} in both dimensions. Its imaging quality is 0.559 in the first window and 0.571 in the final window, with no sustained downward trend across repeated extensions. These scores indicate stable measured visual quality as generated history is reused.

\noindent\textbf{Extension to Text-to-Video.}
We further evaluate our method on 60\,s text-to-video generation using VBench-Long~\cite{vbenchlong}. As shown in \cref{tab:t2v_results}, \method outperforms all compared methods, including LongLive-2.0~\cite{longlive2}. These results support the transferability of our method to long-form video generation under different settings.

\begin{figure*}[!t]
\centering
\includegraphics[width=0.95\textwidth]{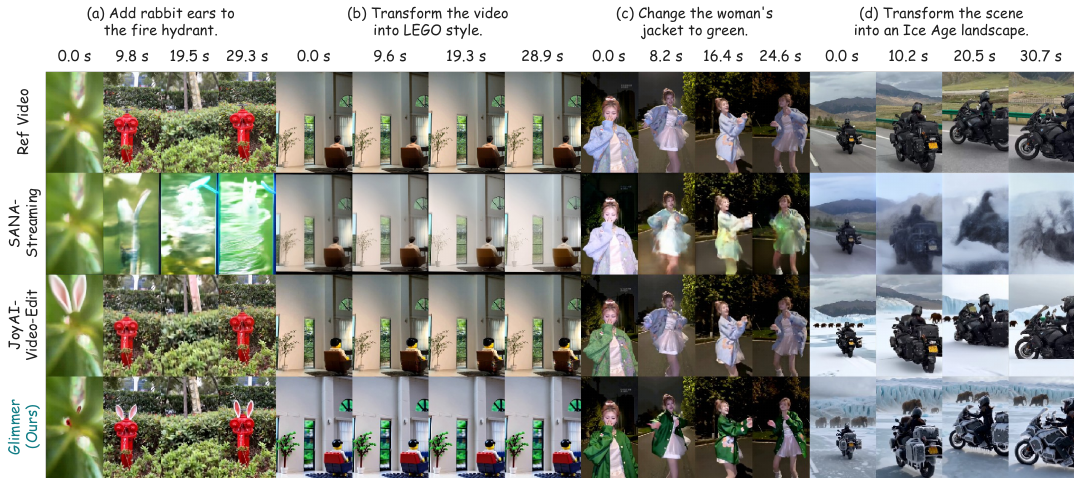}
\caption{\textbf{Qualitative Comparison.} Comparison with state-of-the-art methods. In the first example, first-frame inconsistency prevents sink-based methods from activating hydrants in later frames, whereas our method correctly localizes rabbit ears across different hydrants. }
\label{fig:qualitative_comparison}
\end{figure*}

\stepcounter{figure}
\begin{figure*}[!t]
\centering
\includegraphics[width=0.95\textwidth]{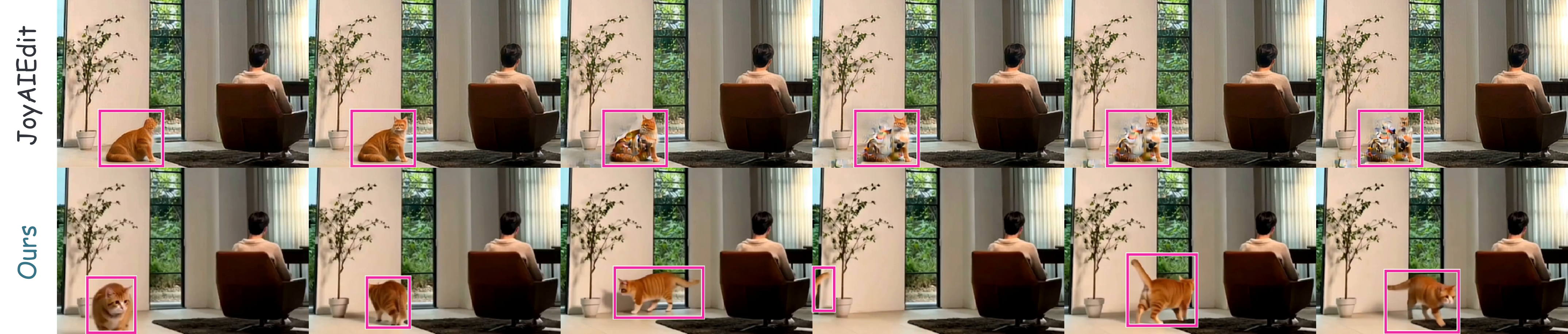}
\caption{\textbf{Liveness of Generated Subjects.} Keyframes for the instruction ``Add a cat,'' compared with JoyAI-Video-Edit~\cite{joyaiedit}. Glimmer can generate subjects with more realistic motion and dynamics, while partly preserving identity as the cat leaves and re-enters the scene.}
\label{fig:liveness}
\end{figure*}

\subsection{Component Ablations}
\Cref{tab:components,tab:sync_flow_ablation,tab:ref_shuffle_ablation} present ablations under the same protocol.

\noindent\textbf{Effects of Each Component.}
In \Cref{tab:components}, Sync Flow is the dominant contributor to gains over teacher forcing: Total increases from 4.805 to 8.136, versus 5.995 (+1.190) for Ref Shuffle alone. The largest benefits appear in rendering quality and edit exclusivity, indicating that regularizing extension helps produce coherent edits while retaining source content. The smaller reference-only gain may reflect camera motion weakening sink-based drift resistance~\cite{longlive,rollingforcing}.

\noindent\textbf{Sync Flow.}
\Cref{tab:sync_flow_ablation} ablates individual Sync Flow components. Removing the Sync Flow loss lowers Total from 8.256 to 5.489, the largest drop among the tested variants, highlighting the importance of velocity-field regularization. Removing stop-gradient lowers Total to 7.999 and reduces all three criterion scores. This suggests that instability in the extension flow can adversely affect the generation flow, supporting our use of directional velocity regularization.

\noindent\textbf{Ref Shuffle.}
We ablate the reference source and shuffle grid size (\cref{tab:ref_shuffle_ablation}).
With a fixed $8\times8$ grid, augmented references improve Total over self-references (8.256 vs.\ 7.946), supporting the benefit of reference augmentation.
\emph{As motivated in \cref{sec:ref_shuffle}, shuffling primarily aims to suppress the unintended reappearance of reference content~\cite{li2026everanimate} by reducing layout dependence while retaining appearance cues, rather than directly improving generation quality.}
Without shuffling, content retained in memory may reappear.
See the supplementary material for qualitative examples.

\subsection{Qualitative Study}
\noindent\textbf{Qualitative Comparison.}
\Cref{fig:qualitative_comparison} shows that \method maintains local additions, attribute edits, and global transformations across changing viewpoints and poses, while the other methods lose edits or distort source content. These examples illustrate persistent edited appearance alongside adaptation to current observations, which is critical for GenAR.

\noindent\textbf{Liveness of Generation.}
\Cref{fig:liveness} compares the generated motion of a newly inserted cat. Glimmer's cat walks across the room and turns, while the compared method largely retains a seated pose. \emph{\textbf{Identity consistency}: The cat also maintains its appearance after leaving and re-entering the camera view, providing qualitative support for Ref Shuffle's role in preserving the subject's identity.}

\section{Conclusion}

We presented \method for end-to-end, instruction-guided GenAR. Sync Flow aligns local velocity statistics between generation and extension, promoting stable denoising with clean-history guidance at inference. Ref Shuffle preserves local appearance cues while reducing dependence on reference layouts. VLM-assisted data synthesis provides aligned editing pairs with lifelike subject motion. Glimmer improves over the compared SOTA by 1.42 VEFX-Reward points and 31.15 human-evaluation points and achieves faster inference.

\section*{LLM Usage Statement}
OpenAI Codex assisted with manuscript editing, terminology consistency, preparation of editable framework diagrams, and LaTeX formatting and compilation checks.

\clearpage

\maketitlesupplementary
\appendix
\setcounter{figure}{0}
\setcounter{table}{0}
\setcounter{equation}{0}
\renewcommand{\thefigure}{S\arabic{figure}}
\renewcommand{\thetable}{S\arabic{table}}
\renewcommand{\theequation}{S\arabic{equation}}

\noindent\fcolorbox{cvprblue}{cvprblue!6}{%
\parbox{\dimexpr\columnwidth-2\fboxsep-2\fboxrule\relax}{%
\centering\textbf{Video demonstrations}\\
Watch the product demos and method comparisons at\\
\projecturltext}}
\par\smallskip

\noindent\textbf{Outline.}
\begin{itemize}
    \item \hyperref[sec:deployment_pipeline]{Product Prototype Pipeline (Sec.~\ref*{sec:deployment_pipeline})}.
    \item \hyperref[sec:supp_experiments]{Supplementary Experiments (Sec.~\ref*{sec:supp_experiments})}.
    \item \hyperref[sec:supp_evaluation]{Evaluation and Deployment Details (Sec.~\ref*{sec:supp_evaluation})}.
\end{itemize}

\section{Product Prototype Pipeline}
\label{sec:deployment_pipeline}
\begin{figure}[t]
\centering
\includegraphics[width=0.7\columnwidth]{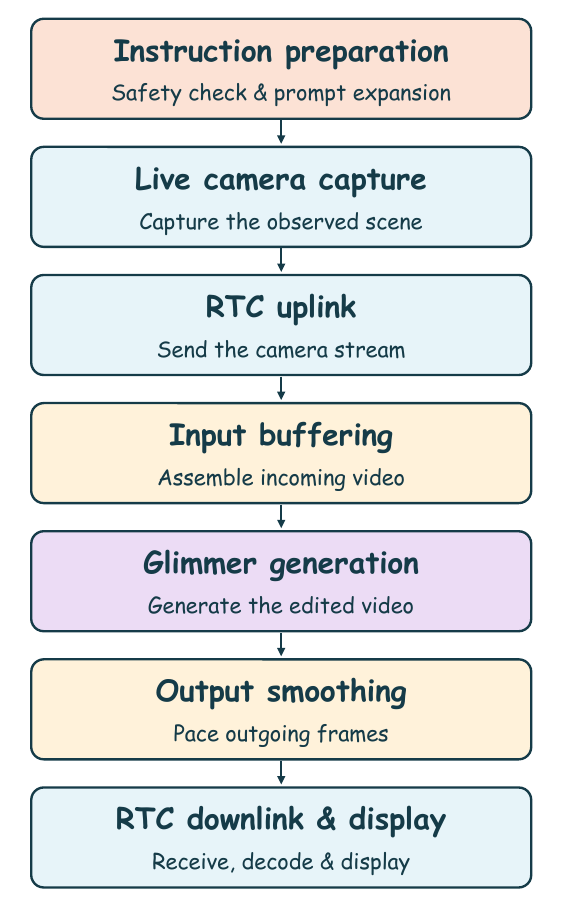}
\caption{\textbf{Product Prototype Pipeline.} Instruction preparation precedes live capture and RTC upload. Input buffering connects the incoming stream to \method; output smoothing, RTC download, and client playback return the augmented view. The prototype explores the feasibility of GenAR as a user-facing application.}
\label{fig:product_prototype}
\end{figure}

To verify the industry-level feasibility of GenAR, we propose to build a product prototype containing several stages. The live prototype connects camera capture, instruction-conditioned generation, and playback (\Cref{fig:product_prototype}), returning edited video as the observed scene changes. The \href{\projectpageurl/\#product-prototyping}{project page} includes two videos showing the product workflow and a live demonstration of the prototype.

\noindent\textbf{Instruction Preparation and Upload.}
Before streaming, the instruction is checked for safety and expanded into a generation prompt. The client then captures the scene and uploads the camera stream over RTC.

\noindent\textbf{Generation and Return.}
An input buffer assembles observed frames for \method. The model generates edited chunks conditioned on the instruction and incoming video; an output buffer paces their return over RTC for client decoding and display. Buffering supports continuous playback of generated chunks but adds to capture-to-display latency.

\section{Supplementary Experiments}
\label{sec:supp_experiments}

GenAR requires robustness to scene changes and stable generation without reliance on a fixed anchor. We investigate the role of Ref Shuffle through two questions: (1) why is reference shuffling needed, and (2) is Ref Shuffle necessary for suppressing drift? These experiments also highlight a key distinction between our method and existing sink-based approaches: although both use the first frame as a reference, our method can suppress drift without a reference.

\subsection{Why Shuffle the Reference?}
\label{sec:supp_shuffle_qualitative}
\label{sec:supp_qualitative}
\emph{Takeaway 1: Appearance memory should not fix the scene layout.} A first-frame reference preserves appearance cues, but can also encourage previously visible content to reappear after the source scene changes. Ref Shuffle preserves local structure within latent blocks while disrupting their global arrangement, reducing the reference's spatial bias.

\begin{figure*}[t]
\centering
\includegraphics[width=\textwidth]{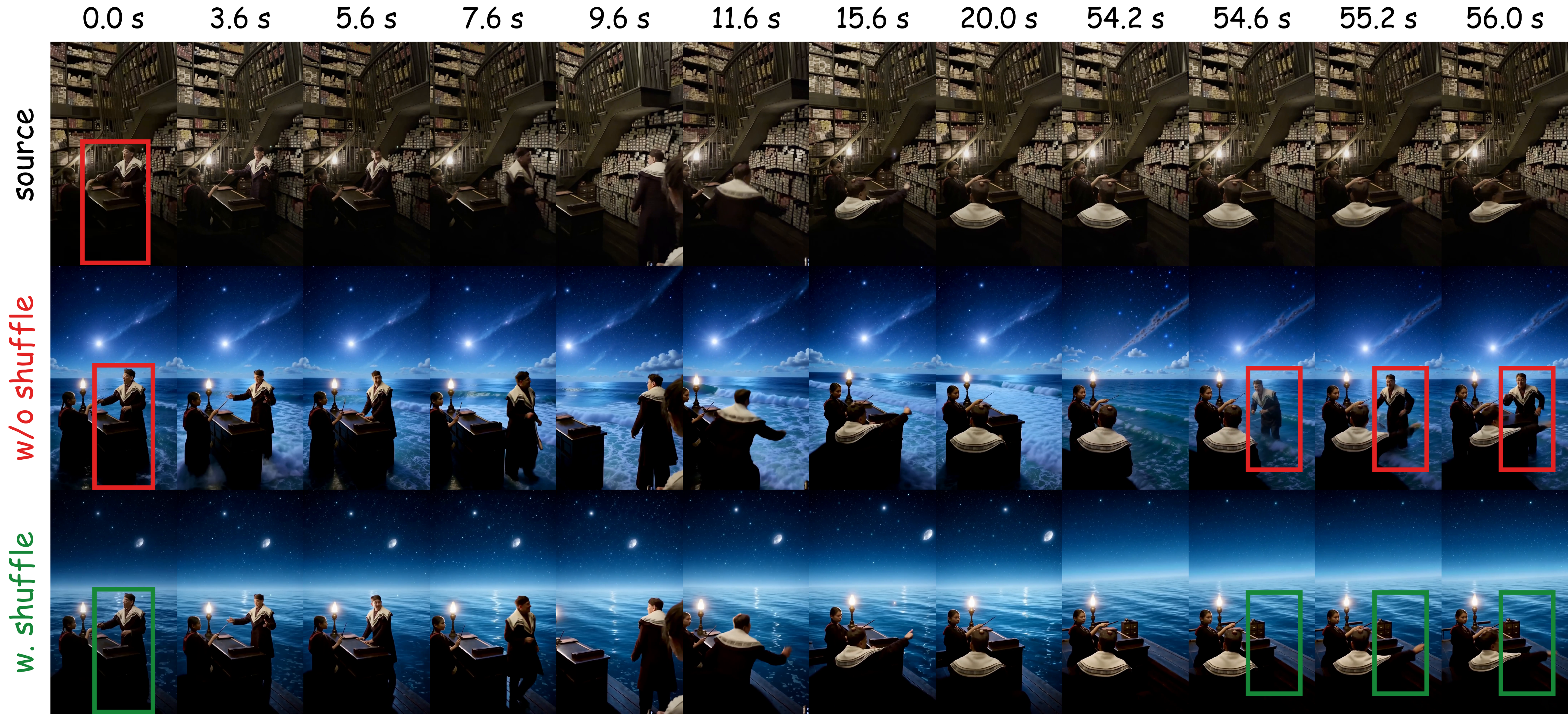}
\caption{\textbf{Ref Shuffle Suppresses Unwanted Reappearance.} Rows show the source, generation without shuffling, and generation with shuffling. Red boxes identify the initially visible person and the standing figure that reappears at 54.6--56.0\,s without shuffling. Green boxes mark the corresponding regions with Ref Shuffle, where this reappearance is absent in the displayed frames.}
\label{fig:supp_shuffle}
\end{figure*}

In \Cref{fig:supp_shuffle}, a standing person moves out of the highlighted region during a background transformation. Without shuffling, a standing figure reappears there at 54.6, 55.2, and 56.0\,s, despite being absent from the corresponding source frames. With Ref Shuffle, this reappearance is absent in the displayed frames. This example supports separating appearance conditioning from reference layout. Compare the red and green boxes across the three timestamps in \Cref{fig:supp_shuffle}. This issue was also observed in~\cite{li2026everanimate}.

\subsection{Is a Reference Needed to Suppress Drift?}
\label{sec:supp_reference_free}
\begin{figure*}[t]
\centering
\includegraphics[width=\textwidth]{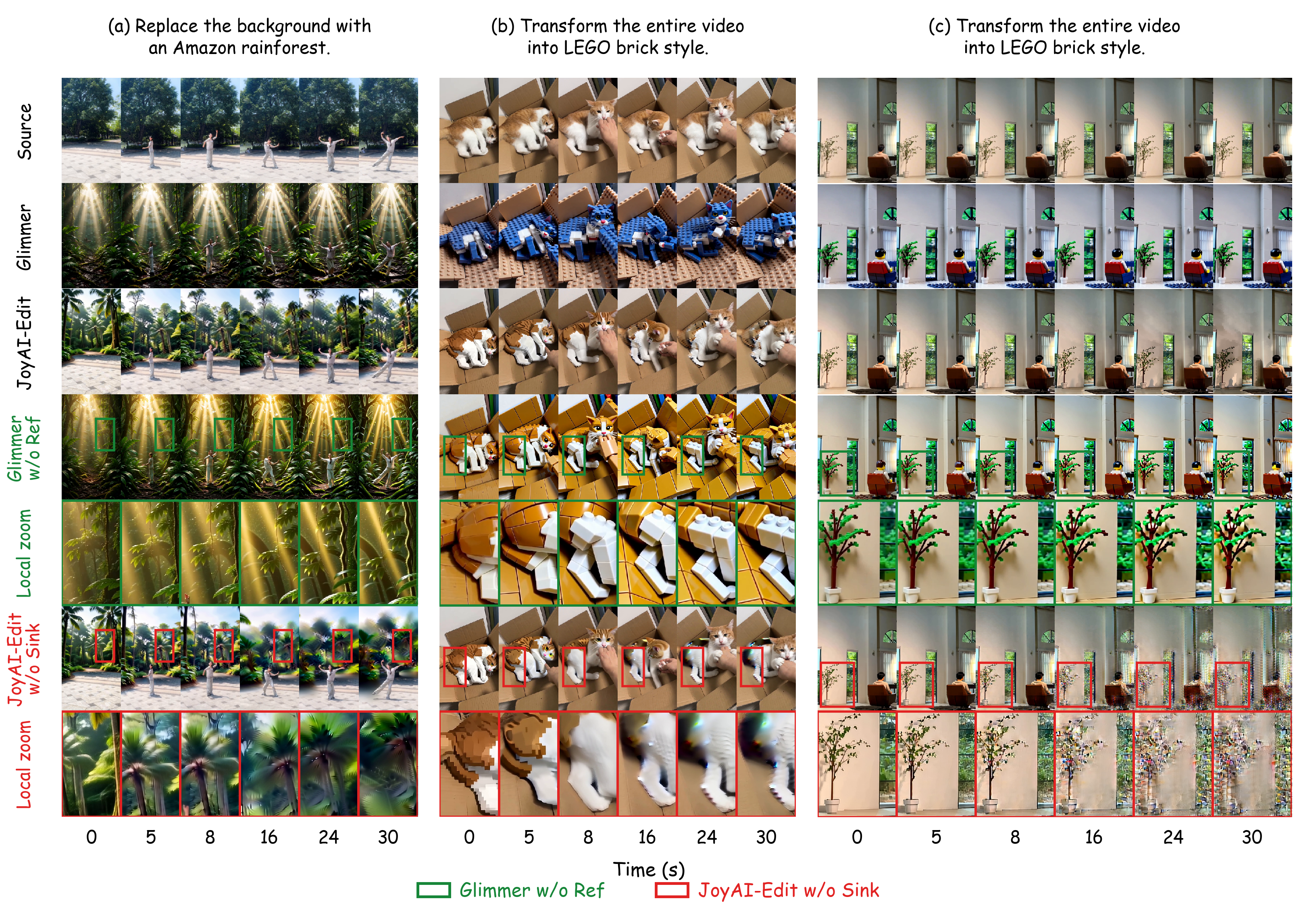}
\caption{\textbf{Drift Resistance without a Persistent Reference.} Three editing examples are sampled at 0, 5, 8, 16, 24, and 30\,s. Rows show the source, \method, JoyAI-Video-Edit, \method without a reference and its local crops, and JoyAI-Video-Edit without a sink and its local crops. Green and red boxes link the crops to the corresponding outputs. \method retains coherent local structure without reference conditioning, whereas the sink-free comparison develops visible degradation in these examples.}
\label{fig:supp_no_reference}
\end{figure*}

\emph{Takeaway 2: Drift resistance and identity memory are distinct capabilities.} \Cref{fig:supp_no_reference} compares \method with and without first-frame reference conditioning, and JoyAI-Video-Edit~\cite{joyaiedit} with and without its first-frame attention sink.

Across the displayed 0--30\,s sequences, reference-free \method retains coherent foliage and block-like structures, whereas sink-free JoyAI-Video-Edit develops texture distortion or structural corruption. Stable local generation therefore need not rely on a fixed appearance anchor. Together with the main-paper component ablation, this supports the role of Sync Flow in drift resistance, although the cross-system comparison alone does not isolate its effect.

Sync Flow aligns denoising behavior but does not provide explicit long-term identity memory. Reference conditioning supplies persistent appearance cues; Ref Shuffle reduces their dependence on the original layout. The two mechanisms thus address complementary requirements of continuous editing.

\section{Evaluation and Deployment Details}
\label{sec:deployment_timing}
\label{sec:implementation_record}
\label{sec:supp_evaluation}

\subsection{Human Criteria and Aggregation}
\label{sec:supp_human}
An independent product team performs blinded assessment with cross-scoring and quality control. \Cref{tab:human_rubric} defines eight criteria: instruction following (IF) gates the score, and the other seven measure quality. Let $Z_{d,i}$ denote the score for criterion $d$ on case $i$, using the common presentation scale. Static and dynamic quality are
\begin{equation}
\begin{aligned}
 Q_i^{\mathrm{stat}}={}&0.22Z_{\mathrm{EE},i}+0.22Z_{\mathrm{RQ},i}
 +0.20Z_{\mathrm{EP},i}\\
 &+0.18Z_{\mathrm{PL},i}+0.18Z_{\mathrm{AES},i},\\
 Q_i^{\mathrm{dyn}}={}&0.60Z_{\mathrm{TS},i}+0.40Z_{\mathrm{SF},i}.
\end{aligned}
\end{equation}
The weights within each group sum to one. The gate is determined by the five-level instruction-following rating:
\begin{equation}
 g(r)=\begin{cases}
 0,&r=1,\\
 0.4,&r=2,\\
 0.8,&r=3,\\
 0.9,&r=4,\\
 1,&r=5.
 \end{cases}
\end{equation}
The per-case score and its equally weighted mean over evaluated cases are
\begin{equation}
\begin{aligned}
 h_i&=g(r_{\mathrm{IF},i})\big(0.6Q_i^{\mathrm{stat}}+0.4Q_i^{\mathrm{dyn}}\big),\\
 \overline h&=\operatorname{mean}_i h_i.
\end{aligned}
\end{equation}
Static and dynamic quality receive weights of 0.6 and 0.4. IF enters only through $g$, avoiding duplicate weighting.

\noindent\textbf{Rationale for the Weights.}
The weights reflect three requirements of live GenAR: instruction fulfillment, visual fidelity, and temporal behavior. The IF gate discounts quality when the requested edit is not achieved. The 0.6/0.4 balance prioritizes visual fidelity while retaining temporal sensitivity; dynamic quality weights stability above state following. We apply the same rule to all methods and report individual criteria and group totals to expose trade-offs. These weights encode application priorities; rankings under alternative weights are not established.

Human scores use a 0--100 scale, with one decimal place for individual criteria and two for Overall. Static and dynamic totals are ungated weighted means $\overline{Q}^{\mathrm{stat}}$ and $\overline{Q}^{\mathrm{dyn}}$, computed from the reported criterion means and rounded to one decimal place. IF is excluded from the static total. Source rounding can slightly affect derived totals. Overall is retained as reported: correlation between instruction fulfillment and quality prevents reconstruction from marginal means. These are criterion ratings, not pairwise preferences.

\subsection{VEFX-Reward-32B}
VEFX-Reward-32B~\cite{vefxbench} receives the source video, instruction, and edited video. Each video is sampled uniformly over its full duration at approximately 4 FPS, preserving its aspect ratio with a limit of 399,360 pixels per frame. Full-duration coverage can still miss brief artifacts between sampled frames.

The evaluator scores instruction following (IF), rendering quality (RQ), and edit exclusivity (EE). Here EE denotes the reward model's criterion; human EE denotes unedited-region preservation. For $d\in\{\mathrm{IF},\mathrm{RQ},\mathrm{EE}\}$, the expected score over four ordered rating levels is
\begin{equation}
 s_{d,i}=1+\sum_{k=1}^{3}P(Y_{d,i}>k),\qquad s_{d,i}\in[1,4].
\end{equation}
The ordinal implementation computes exceedance probabilities as cumulative products of conditional threshold probabilities. For conditional logit $\ell_{d,i,j}$,
\begin{equation}
 P(Y_{d,i}>k)=\prod_{j=1}^{k}\sigma(\ell_{d,i,j}).
\end{equation}
The conditional probabilities therefore cannot be summed directly. Overall averages the sum of the three criterion scores, weighting every source--instruction case equally:
\begin{equation}
 \overline{S}=\operatorname{mean}_i
 (s_{\mathrm{IF},i}+s_{\mathrm{RQ},i}+s_{\mathrm{EE},i}).
\end{equation}
The score lies in $[3,12]$ and is labeled Overall in the main comparison and Total in the ablations. \method scores 9.080 versus 7.661 for JoyAI-Video-Edit~\cite{joyaiedit}, a gain of 1.419 points (1.42 rounded). Rounding can cause a 0.001 difference between Overall and the sum of displayed criterion means. VEFX is applied to our benchmark.

\begin{table*}[t]
\centering\small
\caption{\textbf{Human Evaluation Rubric.} Static criteria concern edit execution and visual fidelity; dynamic criteria concern persistence and correspondence over time. All criteria are interpreted relative to the requested edit.}
\label{tab:human_rubric}
\begin{tabular}{@{}p{0.08\textwidth}p{0.25\textwidth}p{0.61\textwidth}@{}}
\toprule
Group & Criterion & Assessment target\\
\midrule
Static & Instruction following (IF) & Whether the edit satisfies the semantic requirements of the instruction.\\
 & Rendering quality (RQ) & Image clarity and visible defects, including blur and noise.\\
 & Edited-subject\newline preservation (EP) & Retention of instruction-compatible subject characteristics, such as facial identity, body shape, and object attributes.\\
 & Unedited-region\newline preservation (EE) & Preservation of content outside the requested edit; unwanted changes to non-target regions reduce the score.\\
 & Plausibility (PL) & Physical and anatomical plausibility, including checks for implausible proportions and malformed limbs.\\
 & Aesthetics (AES) & Suitability of the visual style, integration with the scene, naturalness, and aesthetic appearance.\\
Dynamic & Temporal stability (TS) & Persistence of the generated edit without intermediate collapse, drift, or loss of control.\\
 & State following (SF) & Whether the edited subject follows changes in the source subject's action, pose, and expression.\\
\bottomrule
\end{tabular}
\end{table*}
\subsection{Training, Inference, and Deployment}
\label{sec:detailed_settings}
\noindent\textbf{Editing Pretraining.}
We adapt the LTX-2.5 backbone through instruction-conditioned I2I pretraining, variable-length V2V training, and in-house V2V adaptation. Clean source tokens condition flow matching on target tokens. Pretraining uses AdamW at $5\times10^{-5}$, BF16 computation, and EMA decay 0.999. Video buckets include $768\times448$, $1280\times704$, and $704\times1280$, with 9--97 frames depending on the stage.

\noindent\textbf{Streaming Adaptation.} We use 32 H200 GPUs, one video pair per GPU, and no gradient accumulation. Attention LoRA has rank/alpha 128/128; AdamW uses a constant learning rate of $2\times10^{-4}$, $(\beta_1,\beta_2)=(0.9,0.999)$, weight decay 0.01, gradient clipping at 1.0, and BF16 computation. Each pair contributes both initial- and extension-chunk losses. Generation flow matching (FM) supervises history and target tokens jointly, while extension FM supervises target tokens. Initial FM, generation FM, extension FM, and Sync Flow have weights $1,1,0.5,1$, respectively; velocity pooling averages $2\times2$ latent cells. Ref Shuffle permutes blocks of $8\times8$ latent cells, preserving their internal structure.

\noindent\textbf{Few-Step Distillation.} A separate DMD2 generator LoRA is initialized from a pretrained T2V adapter on the frozen editing backbone. Distillation uses 64 H200 GPUs with an effective batch of 256, BF16, and separate AdamW optimizers for the generator and fake score, with learning rates $10^{-6}$ and $2\times10^{-7}$. The generator updates once per five critic updates. The teacher uses CFG 5 and STG 1; the student uses CFG 1 and STG 0.

\subsection{Limitations}
\label{sec:supp_limitations}
\noindent\textbf{Motion Blur at Low Frame Rates.}
\method can produce blurred motion at low input frame rates. The VAE compresses time by a factor of eight, yielding a coarse temporal representation that may reduce motion detail. We plan to improve its temporal encoding and reconstruction to better preserve motion under sparse frame sampling.

\noindent\textbf{Anatomical Ambiguity.}
Animals can occasionally exhibit head--tail reversals. The short generated history and limited training coverage of relevant poses and motions are plausible contributors: ambiguous observations may not sufficiently constrain body orientation. Longer effective memory and targeted training data are promising directions.

\FloatBarrier
\end{document}